\documentclass[10pt,twocolumn,letterpaper]{article}

\usepackage[pagenumbers]{cvpr} 

\usepackage{multirow}
\usepackage{xspace}
\usepackage{microtype}
\graphicspath{{figures/}}
\newcommand{\method}{Robotic Reward-R1\xspace}
\newcommand{\up}{$\uparrow$}
\newcommand{\down}{$\downarrow$}
\renewcommand{\paragraph}[1]{\vspace{.4em}\noindent\textbf{#1}}
\usepackage{iftex}
\ifPDFTeX\else\usepackage[T1]{fontenc}\fi

\definecolor{cvprblue}{rgb}{0.21,0.49,0.74}
\usepackage[pagebackref,breaklinks,colorlinks,allcolors=cvprblue]{hyperref}

\def\confName{CVPR}
\def\confYear{2027}

\title{\method: RL-Based Reward Model Training for World-Model-Driven VLA Policy}

\author{Ming Liu$^{1}$\quad Liwen Wang$^{1}$\quad Yunbei Zhang$^{2}$\quad Jingru Cheng$^{3}$\quad Huiyuan Chen$^{4}$\quad Wensheng Zhang$^{1}$\\[0.4em]
{\normalsize $^{1}$Iowa State University\qquad $^{2}$Tulane University\qquad $^{3}$Stanford University\qquad $^{4}$Case Western Reserve University}\\[0.3em]
{\small \href{mailto:pkulium@gmail.com}{\texttt{pkulium@gmail.com}}}\\[0.3em]
{\small Model: \url{https://huggingface.co/pkulium/RoboReward-R1}}
}

\begin{document}
\maketitle
\begin{abstract}
We present \method, a video-language reward model that reasons before it scores and that replaces the task-specific success classifier in world-model-based policy optimization without any in-domain reward training.
Learned world models let Vision--Language--Action (VLA) policies improve by reinforcement learning in imagination, but the reward is still a classifier trained on labeled frames of each target task suite, and this classifier stops working outside the suite it was trained on.
\method is a vision-language model trained with Group Relative Policy Optimization (GRPO) to produce chain-of-thought reasoning followed by a five-level progress score, and it is paired with a clip-construction recipe that controls how many frames, and at what resolution, of an imagined rollout the model sees.
On RoboRewardBench, \method lowers mean absolute error from 0.597 to 0.499 relative to the supervised RoboReward model of the same size, with the gain concentrated on RoboArena, the subset of real policy rollouts (0.992 $\to$ 0.694).
Measured against simulator ground truth on LIBERO, \method detects success with 87.5\%, 93.8\%, and 71.9\% accuracy on three task suites it has never seen, whereas a classifier trained on a different suite is at chance (44--51\%); used as the reward inside a video world model on LIBERO-Spatial, it yields the same policy success as the in-domain classifier (60.0\% vs.\ 60.3\%).
Clip construction is decisive: showing the model 8 frames at 256\,px recovers 9\% of true successes, and showing it 33 frames at 512\,px recovers 83\%.
\end{abstract}

\section{Introduction}
\label{sec:intro}

\begin{figure*}[t]
    \centering
    \includegraphics[width=\linewidth]{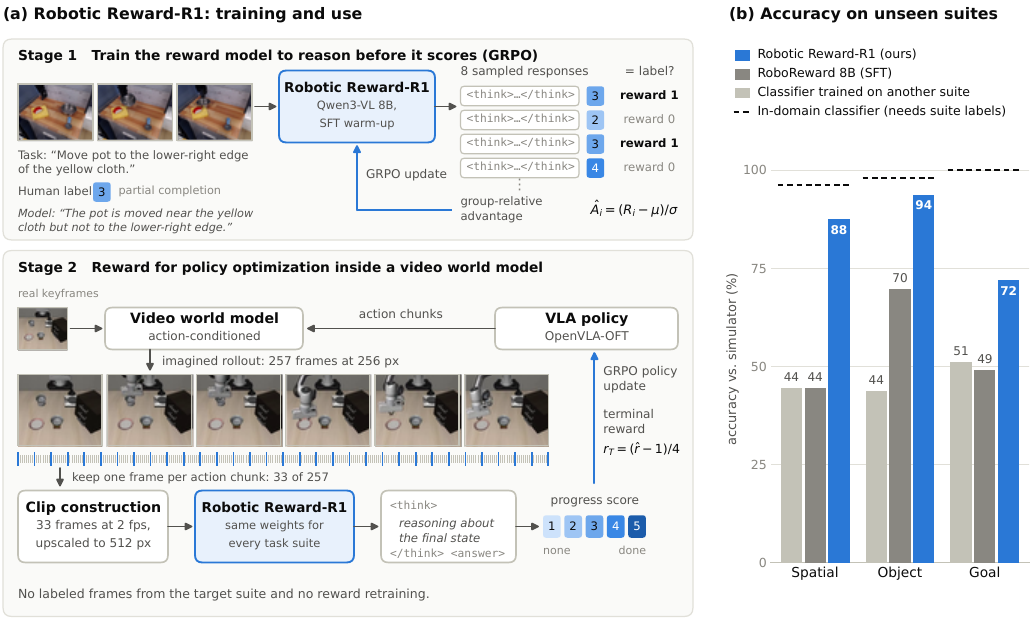}
    \caption{\textbf{Overview.} (a) \emph{Stage 1:} for each episode, \method samples a group of responses, each a chain of reasoning followed by a five-level progress score; a response is rewarded when its score matches the human label, and GRPO updates the model with the group-relative advantage. The episode, its label, and the quoted reasoning are a real RoboRewardBench example; the four sampled scores are illustrative. \emph{Stage 2:} a Vision--Language--Action policy acts inside a video world model started from real keyframes (the frames are one imagined LIBERO-Spatial rollout from our runs). One frame per action chunk is kept and upscaled, \method scores the clip, and the score becomes the terminal reward for the policy update. (b) Success-detection accuracy against simulator ground truth on three LIBERO suites that \method never saw in training (\cref{tab:reward_accuracy}). The transferred classifier is trained on Spatial, or on Object when evaluated on Spatial. The in-domain classifier (dashed) needs labeled frames from each suite.}
    \label{fig:teaser}
\end{figure*}

Reinforcement learning (RL) lets a robot policy improve beyond its demonstrations~\cite{schulman2017proximal,luo2025precise}, and learned video world models now make it possible to run this RL in imagination instead of on hardware~\cite{zhu2025wmpoworldmodelbasedpolicy,xiao2025worldenvleveragingworldmodel,jiang2025world4rldiffusionworldmodels,jiang2026wovrworldmodelsreliable}.
A world model replaces the simulator, but something must still decide whether an imagined rollout succeeded.
In current systems that judge is a small success classifier trained on labeled frames of the target task suite~\cite{jiang2026wovrworldmodelsreliable}.
The classifier is accurate where it was trained, yet every new suite needs new labels and a new classifier, which removes much of the appeal of learning in imagination.

A vision-language model (VLM) is the natural candidate for a reward that does not need retraining~\cite{du2023vision,rocamonde2023vision,baumli2023vision,wang2024rlvlmf,ma2024gvl}.
Off-the-shelf VLMs are not accurate enough~\cite{du2023vision,rocamonde2023vision,lee2026roborewardgeneralpurposevisionlanguagereward}, and RoboReward~\cite{lee2026roborewardgeneralpurposevisionlanguagereward} closed part of the gap by supervised fine-tuning (SFT) on curated episode--score pairs.
We find that this is still not sufficient for the world-model setting.
Asked to judge real LIBERO~\cite{liu2023liberobenchmarkingknowledgetransfer} simulator rollouts, the SFT RoboReward 8B model never predicts a success on LIBERO-Spatial and is at chance on LIBERO-Goal (\cref{tab:reward_accuracy}).

This paper identifies two ingredients that make a VLM reward work in imagination.
The first is \emph{how the reward model is trained}.
We train the model with Group Relative Policy Optimization (GRPO)~\cite{shao2024deepseekmathpushinglimitsmathematical,guo2025deepseek} to generate chain-of-thought reasoning followed by a progress score, rewarding only the correctness of the final score.
SFT fits each episode--score pair independently and tends to memorize~\cite{chu2025sftmemorizesrlgeneralizes}; GRPO compares sampled answers to the same episode and reinforces the reasoning that leads to the right one.
The second ingredient is \emph{what the reward model sees}.
A video-language model subsamples its input video at a fixed rate, so a naively encoded imagined rollout reaches the model as 8 frames of 256\,px video in which the manipulated objects are a few pixels wide.
Keeping one frame per action chunk and upscaling to 512\,px raises the recall of true successes from 9\% to 83\% with the same model (\cref{tab:fidelity}).

We call the resulting model \method.
On RoboRewardBench~\cite{lee2026roborewardgeneralpurposevisionlanguagereward}, \method reduces mean absolute error from 0.597 to 0.499 relative to RoboReward 8B, the SFT model of the same size and training data, and the reduction comes from RoboArena, the subset of real policy rollouts, with parity on the Open X-Embodiment subsets.
We then place \method inside WoVR~\cite{jiang2026wovrworldmodelsreliable}, a world-model-based RL framework for VLA policies~\cite{kim2025fine,black2024pi0visionlanguageactionflowmodel,li2025surveyvisionlanguageactionmodelsembodied}, and evaluate every claim against the ground-truth success flag of the LIBERO simulator.
Under a matched optimization budget on LIBERO-Spatial, \method and the in-domain classifier produce the same policy success (60.0\% and 60.3\%).
The two rewards differ in what they need: the classifier needs labeled frames from the suite being optimized, and its accuracy drops to chance on any other suite, whereas \method is applied unchanged to Spatial, Object, and Goal.

Our contributions are:
\begin{itemize}
    \item \textbf{A reasoning reward model.} GRPO training with chain-of-thought lowers RoboRewardBench MAE by 16\% overall and by 30\% on RoboArena, matches SFT on the Open X-Embodiment subsets, and cuts errors of two or more levels from 14.3\% to 10.5\% (\cref{sec:exp_bench}).
    \item \textbf{Cross-suite transfer, measured against ground truth.} \method reaches 87.5\% / 93.8\% / 71.9\% success-detection accuracy on LIBERO-Spatial / Object / Goal without LIBERO training; a classifier moved across suites scores 44--51\% (\cref{sec:exp_accuracy}).
    \item \textbf{A clip-construction recipe.} Frame count, reasoning, and resolution, in that order, determine whether a VLM reward is usable on world-model rollouts (\cref{sec:exp_fidelity}).
    \item \textbf{Downstream parity without in-domain reward training} on LIBERO-Spatial, with an analysis of why neither reward moves simulator success beyond noise at a 20-step budget (\cref{sec:exp_downstream}).
\end{itemize}

\section{Related Work}
\label{sec:related}

\paragraph{Learned rewards for robotics.}
Early learned rewards were derived from human videos~\cite{sermanet2016unsupervised,shao2020concept,chen2021learning} or robot trajectories~\cite{ma2022vip,ma2023liv,yang2023robot,sontakke2024roboclip}.
VLM-based methods either elicit preferences over images and trajectories and distill them into a reward~\cite{wang2024rlvlmf,venkataraman2024offlinevlm,luu2025erlvlm,singh2025varp}, or read a sparse or dense reward directly from a video~\cite{du2023vision,rocamonde2023vision,baumli2023vision,yang2024rank2reward,alakuijala2024videolanguagecritic,yang2024adapt2reward,venuto2024code,ma2024gvl,zhang2025rewind}.
RoboReward~\cite{lee2026roborewardgeneralpurposevisionlanguagereward} fine-tunes a VLM on a large curated set of episode--score pairs and introduces RoboRewardBench.
We keep its data and rubric and change the training objective from SFT to GRPO with reasoning; we also evaluate the reward on world-model rollouts with simulator ground truth, a setting these works do not study.

\paragraph{RL for reasoning models.}
GRPO~\cite{shao2024deepseekmathpushinglimitsmathematical,guo2025deepseek} trains language models to reason by rewarding final answers, and has been extended to visual reasoning~\cite{feng2025onethinkerallinonereasoningmodel}.
RL fine-tuning has been reported to generalize better than SFT under distribution shift~\cite{chu2025sftmemorizesrlgeneralizes}.
We apply this recipe to reward prediction.

\paragraph{RL post-training of VLA policies.}
On-policy RL improves VLA models beyond imitation~\cite{zang2025rlinfvlaunifiedefficientframework,liu2026rlbringvlageneralization,li2025vlarftvisionlanguageactionreinforcementfinetuning,lu2025vlarlmasterfulgeneralrobotic}, but needs parallel rollouts and resets that real hardware cannot provide; off-policy and human-in-the-loop alternatives~\cite{chen2025conrft,yuan2024policydecoratormodelagnosticonline,luo2025precise} and large robot fleets~\cite{pan2026sopscalableonlineposttraining,zang2026rlinfuserunifiedextensiblerealworld} trade this cost for others.

\paragraph{World models as simulators.}
Pretrained video generators are turned into action-conditioned world models through several conditioning mechanisms~\cite{liao2025genieenvisionerunifiedworld,jiang2025enerverseacenvisioningembodiedenvironments,quevedo2025worldgymworldmodelenvironment,zhu2025irasimfinegrainedworldmodel,guo2025ctrlworldcontrollablegenerativeworld,li2025worldevalworldmodelrealworld}, and are used to evaluate policies~\cite{quevedo2025worldgymworldmodelenvironment,li2025worldevalworldmodelrealworld} or to train them~\cite{zhu2025wmpoworldmodelbasedpolicy,xiao2025worldenvleveragingworldmodel,jiang2025world4rldiffusionworldmodels,jiang2026wovrworldmodelsreliable}.
These systems concentrate on the fidelity of the dynamics and take the reward from a task-specific classifier.
Our work is complementary: we hold the world model fixed and study the reward.

\section{Method}
\label{sec:method}

\method has two parts: a reward model trained with GRPO to reason before scoring (\cref{sec:grpo}), and a procedure that turns an imagined rollout into the clip and the reward used for policy optimization (\cref{sec:clip,sec:integration}).

\subsection{Problem setting}
\label{sec:setting}

A reward model $R_\psi$ receives an episode video $v=(o_1,\dots,o_T)$ and a language instruction $l$, and returns a discrete progress score $r\in\{1,\dots,5\}$.
We use the end-of-episode rubric of RoboReward~\cite{lee2026roborewardgeneralpurposevisionlanguagereward}: 1 (no goal-relevant change), 2 (small but insufficient change), 3 (good progress that violates a major requirement), 4 (correct in region and intent, one minor requirement missed), and 5 (all requirements satisfied).

The reward model is used inside a world-model MDP $(\mathcal{O},\mathcal{A},\hat{P}_\phi,\hat{R}_\psi,\gamma)$~\cite{jiang2026wovrworldmodelsreliable}, in which a learned video model $\hat{P}_\phi(o_{t+1}\mid o_t,a_t)$ replaces the environment dynamics.
A VLA policy $\pi_\theta$ acts in this model, and $\hat{R}_\psi$ scores the resulting imagined trajectory.
The default $\hat{R}_\psi$ in WoVR is a ResNet success classifier applied to every imagined frame,
\begin{equation}
    r_{t+1}=\mathbf{1}\!\left[R^{\text{cls}}_\psi(\tilde{o}_{t+1})\ge 0.5\right],
    \label{eq:binary}
\end{equation}
with the episode terminating at the first positive frame.
The classifier is trained on labeled success and failure frames of the target task suite.

\subsection{Training the reward model to reason with GRPO}
\label{sec:grpo}

\paragraph{From pointwise fitting to group-relative learning.}
SFT minimizes $-\log p_\psi(r\mid v,l)$ over independent episode--score pairs.
This objective supervises one token per episode and gives the model no reason to articulate what it observed.
We instead treat reward prediction as generation: the model writes its reasoning about the final state inside \texttt{<think>} tags and then a score inside \texttt{<answer>} tags, and RL reinforces complete responses whose score is correct.

\paragraph{Objective.}
For each training episode $(v_k,l_k,r_k)$ the model samples a group of $G$ responses $\{y_k^{(i)}\}_{i=1}^{G}$, and each response receives the reward
\begin{equation}
    R\big(y_k^{(i)}\big)=\mathbf{1}\!\left[\hat r\big(y_k^{(i)}\big)=r_k\right],
    \label{eq:reward_fn}
\end{equation}
where $\hat r(\cdot)$ extracts the score from the answer tag.
The advantage of a response is its reward standardized within the group, $\hat A_k^{(i)}=(R(y_k^{(i)})-\mu_k)/\sigma_k$, and the model is updated with the clipped GRPO objective~\cite{guo2025deepseek}
\begin{equation}
\begin{split}
    \mathcal{J}(\psi)=\mathbb{E}\Big[\tfrac{1}{G}\textstyle\sum_{i}\min\!\big(\rho_k^{(i)}\hat A_k^{(i)},\,
    \mathrm{clip}(\rho_k^{(i)},1{-}\epsilon,1{+}\epsilon)\hat A_k^{(i)}\big)\\
    -\,\beta\,D_{\mathrm{KL}}\!\left(\pi_\psi\,\|\,\pi_{\mathrm{ref}}\right)\Big],
\end{split}
    \label{eq:grpo}
\end{equation}
where $\rho_k^{(i)}=\pi_\psi(y_k^{(i)}\mid v_k,l_k)/\pi_{\psi_{\mathrm{old}}}(y_k^{(i)}\mid v_k,l_k)$ and $\pi_{\mathrm{ref}}$ is the initial model.
Because the advantage is relative to other answers for the \emph{same} episode, an episode on which every sample is right or every sample is wrong contributes no policy-gradient signal; learning concentrates on episodes where the model is uncertain, and on the reasoning that separates its correct samples from its incorrect ones.

\paragraph{Data and initialization.}
We train on the RoboReward training set~\cite{lee2026roborewardgeneralpurposevisionlanguagereward}: 45,072 episode--score pairs from Open X-Embodiment and RoboArena, including counterfactually relabeled and temporally clipped negatives.
The model is a Qwen3-VL 8B~\cite{bai2025qwen3vltechnicalreport}.
Following OneThinker~\cite{feng2025onethinkerallinonereasoningmodel}, GRPO starts from an SFT warm-up checkpoint so that sampled scores are meaningful from the first step.
The warm-up is our own SFT of Qwen3-VL 8B on the same training set; it is not the released RoboReward 8B checkpoint, which we use only as a baseline.
Each GRPO step draws 128 episodes and samples $G=8$ responses per episode.
We use a learning rate of $10^{-6}$ with cosine decay, $\epsilon=0.2$, and $\beta=0.04$.

\subsection{Constructing the clip the reward model sees}
\label{sec:clip}

The reward model judges frames synthesized by the world model, and the conversion from rollout to clip determines how much of the rollout reaches the model.
The world model generates $256{\times}256$ frames in chunks of 8 action steps, so a 256-step rollout yields 257 frames.
The Qwen3-VL video front end subsamples its input at 2\,fps~\cite{bai2025qwen3vltechnicalreport}.
Encoding all 257 frames at the native 60\,fps gives a 4-second clip, of which the model receives 8 frames, and at 256\,px the bowls and plates of LIBERO occupy a few pixels each.

We construct the clip as follows.
\emph{(i)} Keep one frame per action chunk, giving 33 frames.
\emph{(ii)} Upscale each frame to $512{\times}512$.
\emph{(iii)} Encode at 2\,fps, so the front end passes every kept frame to the model.
\emph{(iv)} Query the model with chain-of-thought enabled.
All clips of a rollout batch are scored in one batched request to a vLLM server, and reward computation takes under 2\% of a policy-optimization step.

\subsection{Reward for policy optimization in imagination}
\label{sec:integration}

\method scores an imagined episode once, at its end, and the normalized score is the terminal reward:
\begin{equation}
    r_T=\frac{\hat r-1}{4},\qquad r_t=0\ \ \text{for } t<T .
    \label{eq:terminal}
\end{equation}
A score of 5 counts as a success for logging, which keeps the interface of \cref{eq:binary}.
Scores 2--4 still enter the group-relative advantage of the policy update, so a rollout with partial progress ranks above a rollout with none.
We keep the Keyframe-Initialized Rollouts of WoVR~\cite{jiang2026wovrworldmodelsreliable}, which condition the world model on a short prefix of real frames; the reward clip starts at the last conditioning frame, so \method judges only frames the policy produced.

\section{Experiments}
\label{sec:experiments}

The experiments test four claims in turn: GRPO with reasoning yields a more accurate reward model than SFT (\cref{sec:exp_bench}); the resulting model judges unseen task suites where a task-specific classifier cannot (\cref{sec:exp_accuracy}); clip construction governs that accuracy (\cref{sec:exp_fidelity}); and the model can replace the in-domain classifier as the reward for policy optimization in a world model (\cref{sec:exp_downstream}).

\subsection{Reward accuracy on RoboRewardBench}
\label{sec:exp_bench}

\paragraph{Setup.}
RoboRewardBench~\cite{lee2026roborewardgeneralpurposevisionlanguagereward} contains 2,831 episodes with human-verified progress scores: 1,000 RoboArena episodes, which are real policy rollouts on the DROID platform, and 1,831 episodes from 22 Open X-Embodiment (OXE) datasets.
We compare \method with the released RoboReward 8B, an SFT model with the same backbone and training data, which answers with a score and no reasoning.
We evaluate both models ourselves under one protocol and report mean absolute error (MAE) between predicted and labeled scores, exact and within-one accuracy, and Kendall's $\tau$.
Confidence intervals are 95\% paired bootstrap intervals over episodes.

\begin{table}[t]
    \centering
    \small
    \setlength{\tabcolsep}{2.5pt}
    \caption{\textbf{RoboRewardBench} (2,831 episodes), both models evaluated by us under the same protocol. MAE is averaged over episodes. GRPO with reasoning improves every aggregate metric; the gain comes from RoboArena, and the OXE subsets are at parity.}
    \label{tab:reward_bench}
    \begin{tabular}{lcc}
        \toprule
        & RoboReward 8B & \method \\
        & (SFT) & (GRPO + CoT) \\
        \midrule
        MAE, all \down                 & 0.597 & \textbf{0.499} \\
        MAE, RoboArena \down & 0.992 & \textbf{0.694} \\
        MAE, OXE \down & \textbf{0.381} & 0.392 \\
        \midrule
        Exact acc.\ (\%) \up        & 60.8 & \textbf{64.5} \\
        Within-one acc.\ (\%) \up   & 85.7 & \textbf{89.5} \\
        Kendall's $\tau$ \up           & 0.647 & \textbf{0.724} \\
        Off by $\ge 2$ (\%) \down & 14.3 & \textbf{10.5} \\
        Mean signed error              & $-0.115$ & $\mathbf{-0.031}$ \\
        \bottomrule
    \end{tabular}
\end{table}

\begin{figure*}[t]
    \centering
    \includegraphics[width=0.92\linewidth]{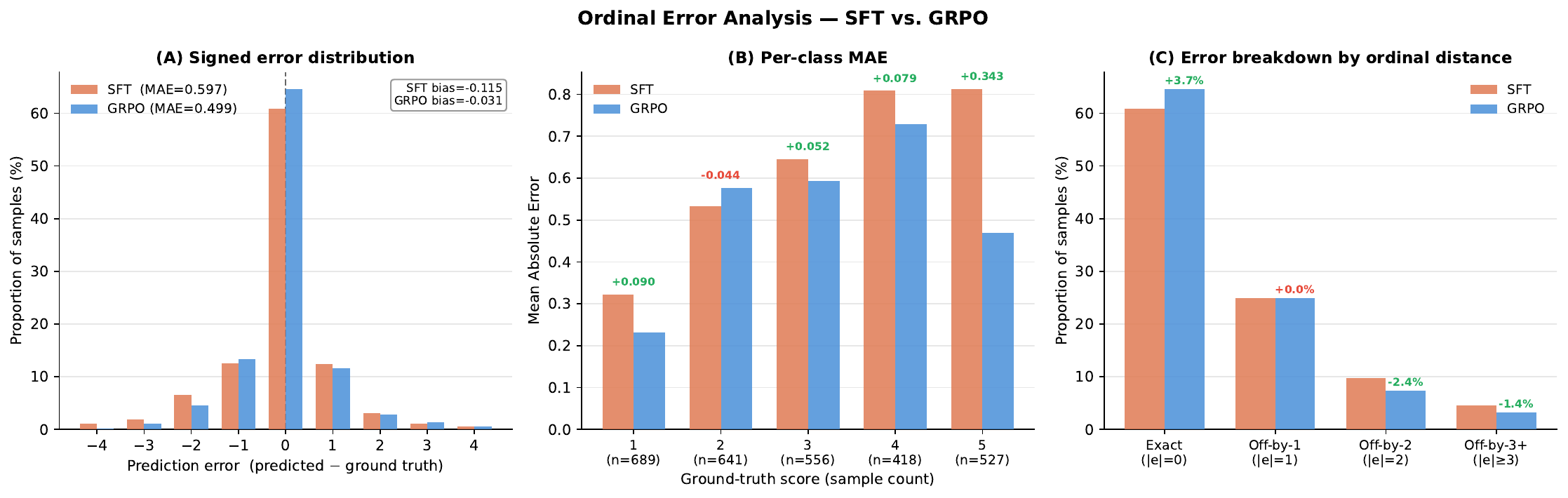}
    \caption{\textbf{Ordinal error analysis on RoboRewardBench} (SFT: RoboReward 8B; GRPO: \method). (A) Signed error: \method places more mass at zero and less in the tails. (B) Per-class MAE: the gains are at score 1 (no success) and score 5 (perfect completion); the intermediate scores change little. (C) Errors of two or more levels fall from 14.3\% to 10.5\%.}
    \label{fig:ordinal_error}
\end{figure*}

\paragraph{Results.}
\Cref{tab:reward_bench} shows that \method lowers overall MAE from 0.597 to 0.499 (difference 0.098, 95\% CI [0.063, 0.133]).
The improvement comes from RoboArena, where MAE falls by 30\% (0.992 $\to$ 0.694; difference CI [0.230, 0.367]), exact accuracy rises from 40.1\% to 52.7\%, and Kendall's $\tau$ rises from 0.423 to 0.625.
On the OXE subsets the two models are statistically indistinguishable (0.381 vs.\ 0.392; difference CI [$-0.047$, 0.024]), and the per-dataset breakdown below shows wins and losses on both sides.
RoboArena is the part of the benchmark closest to our use case: its episodes are rollouts of learned policies with naturally occurring failures, whereas many OXE negatives are synthesized by relabeling or clipping demonstrations.

\paragraph{Per-dataset results.}
\Cref{tab:per_dataset} lists MAE for each of the 23 datasets in RoboRewardBench.
\method is better on 8 datasets, tied on 2, and worse on 13.
The largest gains are on RoboArena, IAMLab pick-up-insert, Stanford Hydra, and DROID, and the largest loss is on Berkeley RPT.
Averaging over datasets instead of episodes gives 0.410 for RoboReward 8B and 0.402 for \method, since RoboArena then carries one twenty-third of the weight instead of 35\%.
The overall improvement in \cref{tab:reward_bench} is therefore an improvement on RoboArena.

\begin{table}[t]
    \centering
    \small
    \setlength{\tabcolsep}{4pt}
    \caption{\textbf{Per-dataset MAE on RoboRewardBench} (\down), our evaluation of both models.}
    \label{tab:per_dataset}
    \begin{tabular}{lrcc}
        \toprule
        Dataset & $n$ & SFT & \method \\
        \midrule
        RoboArena                 & 1000 & 0.992 & \textbf{0.694} \\
        Austin Sirius             & 87  & \textbf{0.609} & 0.632 \\
        Berkeley Autolab UR5      & 100 & 0.180 & 0.180 \\
        Berkeley Fanuc            & 91  & \textbf{0.198} & 0.330 \\
        Berkeley MVP              & 71  & 0.127 & 0.127 \\
        Berkeley RPT              & 86  & \textbf{0.326} & 1.000 \\
        Bridge                    & 100 & \textbf{0.170} & 0.240 \\
        CMU Play Fusion           & 92  & 0.424 & \textbf{0.304} \\
        DLR EDAN                  & 19  & 0.158 & \textbf{0.000} \\
        DROID                     & 100 & 0.780 & \textbf{0.560} \\
        Fractal (RT-1)            & 100 & \textbf{0.190} & 0.280 \\
        IAMLab pick-up-insert     & 83  & 1.000 & \textbf{0.133} \\
        Jaco Play                 & 100 & \textbf{0.150} & 0.290 \\
        KAIST Nonprehensile       & 53  & \textbf{0.321} & 0.396 \\
        RoboTurk                  & 97  & \textbf{0.381} & 0.433 \\
        Stanford Hydra            & 91  & 0.659 & \textbf{0.352} \\
        Taco Play                 & 91  & \textbf{0.121} & 0.374 \\
        Tokyo U LSMO              & 71  & 0.620 & \textbf{0.408} \\
        UCSD Kitchen              & 95  & \textbf{0.242} & 0.432 \\
        UCSD Pick-and-Place       & 100 & 0.080 & \textbf{0.070} \\
        UTokyo PR2 Tabletop       & 73  & \textbf{0.205} & 0.315 \\
        UTokyo xArm Bimanual      & 71  & \textbf{1.070} & 1.211 \\
        VIOLA                     & 60  & \textbf{0.433} & 0.483 \\
        \midrule
        Mean over episodes        & 2831 & 0.597 & \textbf{0.499} \\
        Mean over datasets        & 23   & 0.410 & \textbf{0.402} \\
        \bottomrule
    \end{tabular}
\end{table}

\paragraph{Relation to published numbers.}
The RoboReward paper~\cite{lee2026roborewardgeneralpurposevisionlanguagereward} reports for RoboReward 8B a group-wise MAE of 0.665 overall, 0.768 on RoboArena, and 0.660 on the OXE subsets.
Our evaluation of the same checkpoint gives 0.597 averaged over episodes and 0.410 averaged over datasets, with 0.992 on RoboArena and 0.381 on OXE, so the published protocol differs from ours in prompt, frame sampling, or aggregation.
For this reason every comparison in this paper uses numbers we measured ourselves under one protocol.

\begin{figure*}[t]
    \centering
    \includegraphics[width=\linewidth]{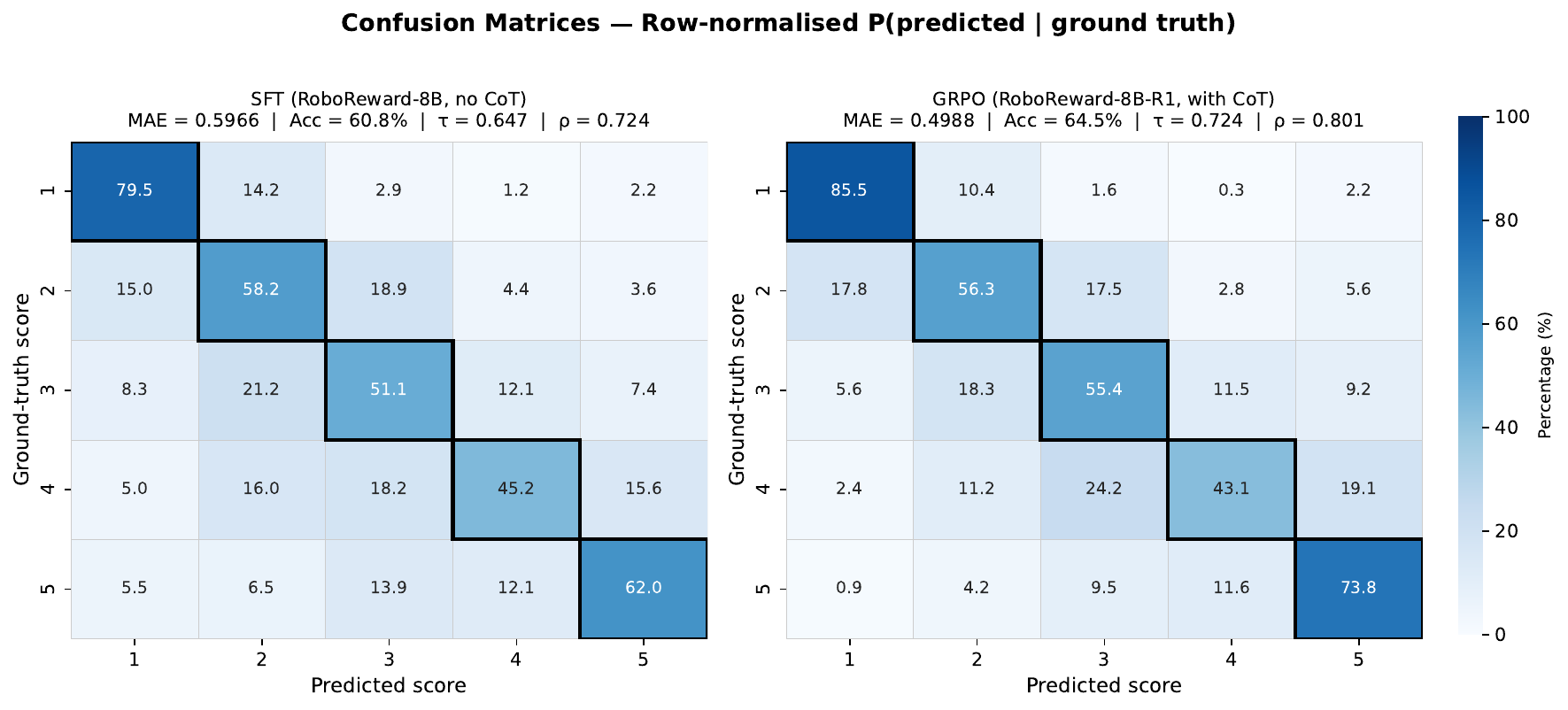}
    \caption{\textbf{Row-normalized confusion matrices on RoboRewardBench} (SFT: RoboReward 8B; GRPO: \method). Each cell is the percentage of episodes with labeled score $r$ (row) predicted as $\hat r$ (column).}
    \label{fig:confusion}
\end{figure*}

\begin{figure*}[t]
    \centering
    \includegraphics[width=\linewidth]{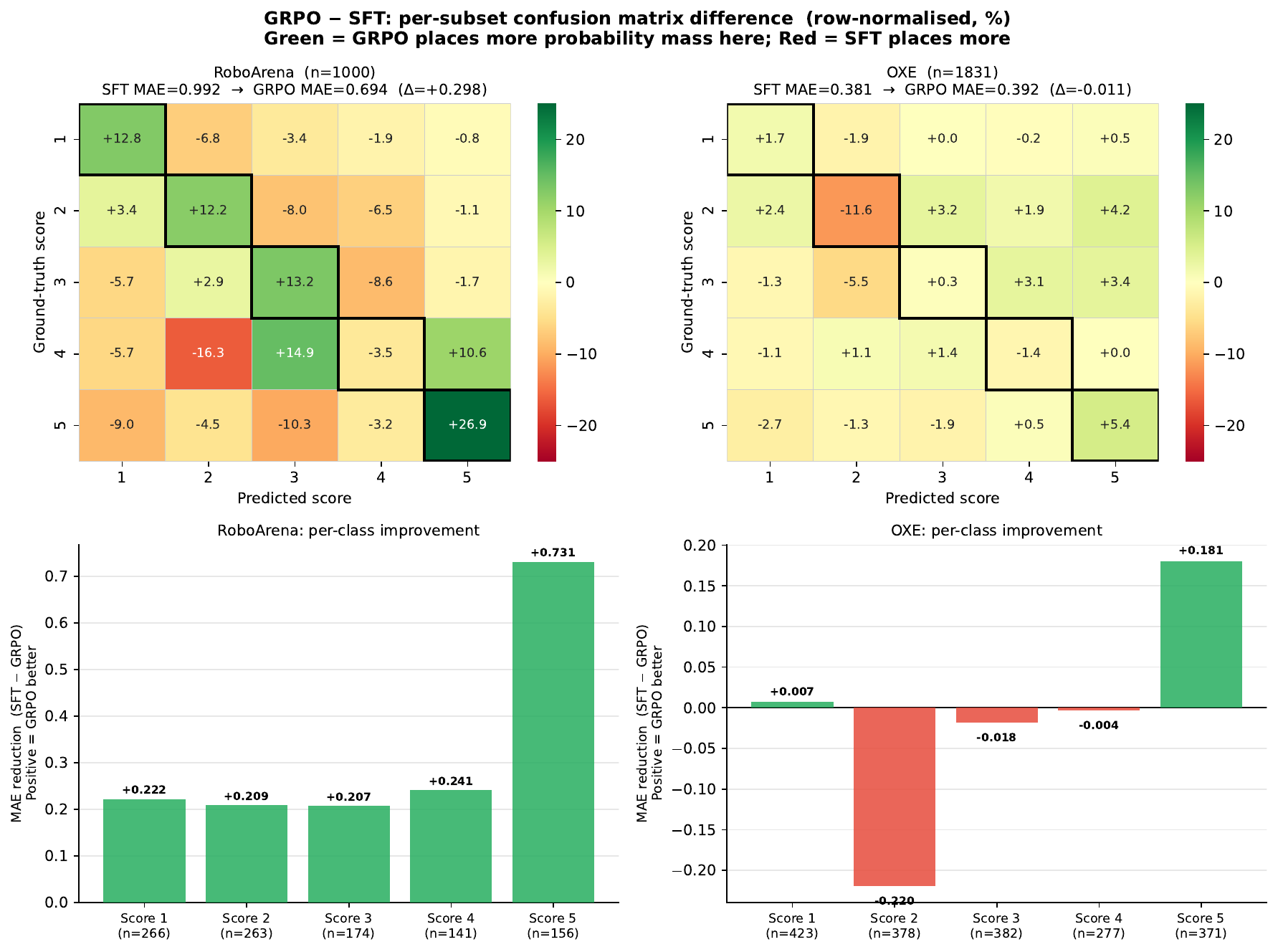}
    \caption{\textbf{Per-subset difference.} Top: \method minus SFT in row-normalized confusion matrices for RoboArena (left) and OXE (right). Bottom: per-class MAE reduction; positive bars favor \method. The gains are on RoboArena.}
    \label{fig:subset}
\end{figure*}

\paragraph{Where the errors go.}
\Cref{fig:ordinal_error} breaks the errors down by class.
The improvement of \method is concentrated at the two ends of the scale: accuracy on score 1 rises from 79.5\% to 85.5\%, and accuracy on score 5 rises from 62.0\% to 73.8\%, with the MAE of score 5 falling from 0.812 to 0.469.
Accuracy on the intermediate scores 2--4 changes by under five points in either direction.
The SFT model under-predicts progress on average (mean signed error $-0.115$), and \method removes most of this bias ($-0.031$).
The row-normalized confusion matrices in \cref{fig:confusion} show the same pattern over all predicted scores, and \cref{fig:subset} splits the change by subset: the per-class gains are on RoboArena.
The two end classes are the ones that decide success detection, which is the use we examine next.

\subsection{Success detection against simulator ground truth}
\label{sec:exp_accuracy}

\paragraph{Setup.}
This experiment measures reward accuracy independently of any world model.
We roll out the base VLA policy in the LIBERO simulator~\cite{liu2023liberobenchmarkingknowledgetransfer}, record every frame together with the simulator success flag, and ask each reward model to judge the episode exactly as during policy optimization (\cref{sec:clip}).
We collect 160 episodes on LIBERO-Spatial and 96 each on LIBERO-Object and LIBERO-Goal; the base policy succeeds on 56\%, 44\%, and 51\% of them.
A predicted success is a score of 5 for the VLM rewards and a positive output on any frame for the classifier.
We compare four rewards: the in-domain ResNet classifier of WoVR, trained on the evaluated suite; the same classifier trained on Spatial and applied to another suite; RoboReward 8B (SFT) in its native no-reasoning format; and \method.
None of the VLM rewards has seen LIBERO data.

\begin{table*}[t]
    \centering
    \small
    \caption{\textbf{Success-detection accuracy against LIBERO simulator ground truth} on base-policy rollouts. Each cell is accuracy / recall / AUC. A classifier moved to a suite it was not trained on is at chance; \method, which has seen no LIBERO data, is applied unchanged to all three suites. Bold marks the best reward that uses no labels from the evaluated suite.}
    \label{tab:reward_accuracy}
    \resizebox{\linewidth}{!}{%
    \begin{tabular}{llccc}
        \toprule
        Reward model & Labels from evaluated suite & Spatial ($n{=}160$) & Object ($n{=}96$) & Goal ($n{=}96$) \\
        \midrule
        ResNet classifier, in-domain~\cite{jiang2026wovrworldmodelsreliable} & required & 0.963 / 1.00 / 1.00 & 0.979 / 1.00 / 1.00 & 1.000 / 1.00 / 1.00 \\
        \midrule
        ResNet classifier, trained on Spatial & none & --                  & 0.438 / 1.00 / 0.31 & 0.510 / 0.04 / 0.47 \\
        RoboReward 8B (SFT), no reasoning~\cite{lee2026roborewardgeneralpurposevisionlanguagereward} & none & 0.444 / 0.00 / 0.50 & 0.698 / 0.31 / 0.83 & 0.490 / 0.41 / 0.50 \\
        \method (ours)                   & none & \textbf{0.875} / 0.83 / 0.90 & \textbf{0.938} / 0.98 / 0.95 & \textbf{0.719} / 0.67 / 0.84 \\
        \bottomrule
    \end{tabular}}
\end{table*}

\paragraph{Results.}
\Cref{tab:reward_accuracy} supports three observations.
\emph{First}, the in-domain classifier is the most accurate judge on every suite (96--100\%).
This accuracy is purchased with labeled frames from the suite being optimized.
\emph{Second}, the accuracy of the classifier does not transfer.
The Spatial classifier labels every Object rollout a success and nearly every Goal rollout a failure, for accuracies of 43.8\% and 51.0\%; a classifier trained on Object and applied to Spatial scores 44.4\%.
\method reaches 87.5\%, 93.8\%, and 71.9\% on the same three suites with no suite-specific training.
\emph{Third}, the SFT reward model does not provide this transfer: RoboReward 8B never predicts a success on Spatial and is at chance on Goal.
The last two rows of \cref{tab:reward_accuracy} share the backbone and the training data; they differ in GRPO training with reasoning and in the SFT run that precedes it (\cref{sec:grpo}).

\paragraph{Failure analysis.}
On Spatial, 11 of the 15 successes that \method misses belong to one task, ``put the black bowl in the top drawer of the wooden cabinet'', in which the drawer occludes the bowl in the rendered view.
On the other nine tasks \method is 92--100\% accurate, and on two of them (``on the stove'', ``on the ramekin'') it exceeds the in-domain classifier, which produces false positives there.
Goal is the hardest suite for \method (71.9\%, AUC 0.84); its instructions involve drawers, stoves, and cabinets whose goal states are less visually distinct than object placement.
With $n{=}96$, the 95\% interval on the Goal accuracy is about $\pm 9$ points, so 71.9\% remains well above the chance-level alternatives.

\begin{figure}[t]
    \centering
    \includegraphics[width=\linewidth]{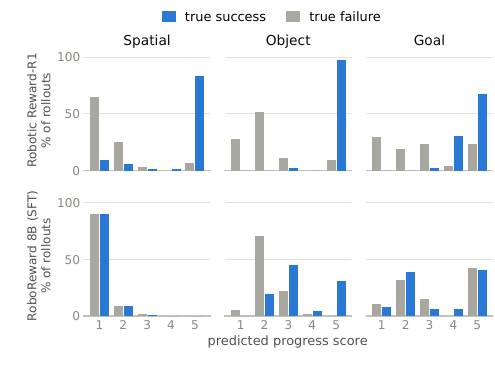}
    \caption{\textbf{Predicted progress score for truly successful and truly failed rollouts} (simulator ground truth), as a share of each class. \method separates the two classes on all three suites; the SFT model assigns them nearly the same scores on Spatial and Goal.}
    \label{fig:score_dist}
\end{figure}

\paragraph{Score distributions.}
\Cref{fig:score_dist} shows the full five-level output behind these accuracies.
\method places 83\%, 98\%, and 67\% of the true successes at score 5 and most true failures at scores 1--2.
The SFT model gives successes and failures nearly identical distributions on Spatial, where 90\% of both receive score 1, and on Goal.
On Goal, 15 of the 16 successes that \method misses receive score 4; counting scores of 4 or 5 as success would raise Goal accuracy from 71.9\% to 85.4\%, but we keep the threshold at 5 on every suite and do not tune it per suite.

\subsection{What the reward model must see}
\label{sec:exp_fidelity}

This ablation tests the clip-construction recipe of \cref{sec:clip} on the 160 labeled Spatial rollouts, holding the reward model fixed.

\begin{table}[t]
    \centering
    \small
    \caption{\textbf{Effect of clip construction} on success detection (\method, LIBERO-Spatial, $n{=}160$). ``Frames'' is the number of frames that reach the model after its 2\,fps subsampling. The first row is the naive native-frame-rate encoding; the last row is our recipe.}
    \label{tab:fidelity}
    \begin{tabular}{ccccc}
        \toprule
        Resolution & Frames & CoT & Accuracy \up & Recall \up \\
        \midrule
        256\,px & 8  & \checkmark & 0.494 & 0.09 \\
        512\,px & 8  & \checkmark & 0.569 & 0.25 \\
        256\,px & 33 & \checkmark & 0.825 & 0.71 \\
        512\,px & 33 & --         & 0.750 & 0.83 \\
        512\,px & 33 & \checkmark & \textbf{0.875} & \textbf{0.83} \\
        \bottomrule
    \end{tabular}
\end{table}

\Cref{tab:fidelity} ranks the three factors.
Frame count matters most: with 8 frames the model recovers 9\% of true successes at 256\,px and 25\% at 512\,px, and with 33 frames it recovers 71\% even at 256\,px.
Reasoning is second: with the full clip, disabling chain-of-thought leaves recall at 83\% but lowers accuracy from 87.5\% to 75.0\%, so reasoning removes false positives.
Resolution is third (82.5\% $\to$ 87.5\% at 33 frames).
The first row is not a contrived baseline.
It is what a standard video pipeline produces from a world-model rollout, and with it \method rated nearly every imagined rollout a failure, the policy update received almost no signal, and optimization did not progress.

\subsection{Policy optimization inside a world model}
\label{sec:exp_downstream}

\paragraph{Setup.}
We use the open implementation of WoVR in RLinf~\cite{yu2025rlinf} with the released Wan2.2-based~\cite{wan2025wanopenadvancedlargescale} action-conditioned world model for LIBERO-Spatial.
The base policy is OpenVLA-OFT~\cite{kim2025fine} fine-tuned on one demonstration per task.
The policy is optimized with GRPO entirely inside the world model, with 64 parallel imagined environments, groups of 8, 256-step rollouts, and 512 trajectories per optimization step.
Our budget is one node with two GPUs, so each run has 20 optimization steps (10,240 imagined trajectories) and is repeated with two seeds.
The two arms differ only in the reward: the in-domain ResNet classifier (\cref{eq:binary}) or \method (\cref{eq:terminal}).
Every policy is evaluated in the LIBERO simulator on 480 episodes (96 parallel environments for 5 epochs, 10 tasks, 256-step horizon), so all success rates are ground truth; the 95\% interval of one such evaluation is about $\pm 4.4$ points.
Seed 1 of each arm is evaluated at optimization steps 5, 10, 15, and 20, and seed 2 at steps 10 and 20.

\begin{table}[t]
    \centering
    \small
    \setlength{\tabcolsep}{4pt}
    \caption{\textbf{LIBERO-Spatial success (\%) in the simulator} after policy optimization in the world model, by optimization step. Each entry is 480 simulator episodes; ``Mean'' averages the two seeds at step 20. The classifier is trained on labeled Spatial frames; \method uses none. The base policy scores 58.8. Seed 2 was evaluated at steps 10 and 20 only.}
    \label{tab:libero}
    \begin{tabular}{lcccccc}
        \toprule
        Reward & Seed & 5 & 10 & 15 & 20 & Mean \\
        \midrule
        \multirow{2}{*}{Classifier} & 1 & 56.9 & 58.8 & 56.5 & 59.8 & \multirow{2}{*}{60.3} \\
                                               & 2 & --   & 59.8 & --   & 60.8 & \\
        \midrule
        \multirow{2}{*}{\method} & 1 & 57.5 & 60.4 & 58.8 & 58.5 & \multirow{2}{*}{60.0} \\
                                               & 2 & --   & 57.7 & --   & 61.5 & \\
        \bottomrule
    \end{tabular}
\end{table}

\paragraph{Results.}
\Cref{tab:libero} shows that the two rewards are indistinguishable at this budget: 60.3\% for the in-domain classifier and 60.0\% for \method at step 20, against 58.8\% for the base policy.
The individual seeds at step 20 are 59.8\% and 60.8\% for the classifier and 58.5\% and 61.5\% for \method, so the spread between seeds exceeds the gap between rewards.
\method therefore matches the classifier without the labeled Spatial frames the classifier was trained on.
Neither reward improves on the base policy by more than the evaluation noise, and we do not claim a downstream gain for either.
WoVR reports 81.5\% on this suite with its full schedule of 100 optimization steps and world-model co-evolution on 2,500 real rollouts~\cite{jiang2026wovrworldmodelsreliable}; our runs are a controlled comparison of reward signals at one fifth of that schedule and without co-evolution.

\paragraph{Optimizing the reward versus optimizing the task.}
Both rewards were optimized inside the world model.
Over the 20 steps, the fraction of imagined rollouts judged successful rose from 0.38 to 0.50 under \method and from 0.39 to 0.57 under the classifier, while simulator success moved by at most two points.
At the first step, before the policy changed, the two rewards agreed on the imagined success rate (38--41\% for \method, 39--44\% for the classifier), so world-model artifacts did not break \method.
The policy learns to satisfy either reward in imagination faster than that improvement transfers to the simulator.
Given the reward accuracies of \cref{tab:reward_accuracy}, the binding constraint in this regime is the fidelity of the world model and the length of the schedule, not the reward.

\paragraph{Behavior under a broken world model.}
\method is not a remedy for a world model that fails.
In a preliminary run on LIBERO-Object the world model was conditioned on start frames from the wrong suite; every imagined rollout degraded into texture noise within a few chunks, and \method scored all of them as failures.
This is the correct judgment, and it leaves the policy with no signal to optimize.
We therefore report no policy-optimization results on Object.

\section{Limitations}
\label{sec:limitations}

We show downstream parity, not a gain: the policy-optimization study covers one suite, 20 optimization steps, and two seeds, and neither reward moved simulator success beyond noise.
Policy optimization on a suite with no classifier, where \method should matter most, is not evaluated.
Where labels for the target suite exist, the in-domain classifier remains the more accurate judge (96--100\% vs.\ 72--94\%).
The RoboRewardBench gain comes from RoboArena; on the OXE subsets GRPO only matches SFT.
\method scores an episode once at its end, and occlusion in the single camera view causes most of its misses on LIBERO-Spatial.

\section{Conclusion}
\label{sec:conclusion}

A video-language reward model can replace the task-specific classifier in world-model-based policy optimization if it is trained to reason (here with GRPO) and sees imagined rollouts at enough frames and resolution.
\method then detects success on three unseen LIBERO suites at 72--94\% accuracy and matches the in-domain classifier as a reward on LIBERO-Spatial; without reasoning or with 8-frame clips, it fails.
Whether this transfer also yields better policies remains to be tested with longer schedules and on suites without a classifier.

{
    \small
    \bibliographystyle{ieeenat_fullname}
    \bibliography{main}

\begin{thebibliography}{52}
\providecommand{\natexlab}[1]{#1}
\providecommand{\url}[1]{\texttt{#1}}
\expandafter\ifx\csname urlstyle\endcsname\relax
  \providecommand{\doi}[1]{doi: #1}\else
  \providecommand{\doi}{doi: \begingroup \urlstyle{rm}\Url}\fi

\bibitem[Alakuijala et~al.(2024)Alakuijala, McLean, Woungang, Farsad, Kaski,
  Marttinen, and Yuan]{alakuijala2024videolanguagecritic}
Minttu Alakuijala, Reginald McLean, Isaac Woungang, Nariman Farsad, Samuel
  Kaski, Pekka Marttinen, and Kai Yuan.
\newblock Video-language critic: Transferable reward functions for
  language-conditioned robotics.
\newblock \emph{arXiv preprint arXiv:2405.19988}, 2024.

\bibitem[Bai et~al.(2025)Bai, Cai, Chen, Chen, Chen, Cheng, Deng, Ding, Gao,
  Ge, Ge, Guo, Huang, Huang, Huang, Hui, Jiang, Li, Li, Li, Li, Lin, Lin, Liu,
  Liu, Liu, Liu, Liu, Liu, Lu, Luo, Lv, Men, Meng, Ren, Ren, Song, Sun, Tang,
  Tu, Wan, Wang, Wang, Wang, Wang, Xie, Xu, Xu, Xu, Yang, Yang, Yang, Yang, Yu,
  Zhang, Zhang, Zhang, Zheng, Zhong, Zhou, Zhou, Zhou, Zhu, and
  Zhu]{bai2025qwen3vltechnicalreport}
Shuai Bai, Yuxuan Cai, Ruizhe Chen, Keqin Chen, Xionghui Chen, Zesen Cheng,
  Lianghao Deng, Wei Ding, Chang Gao, Chunjiang Ge, Wenbin Ge, Zhifang Guo,
  Qidong Huang, Jie Huang, Fei Huang, Binyuan Hui, Shutong Jiang, Zhaohai Li,
  Mingsheng Li, Mei Li, Kaixin Li, Zicheng Lin, Junyang Lin, Xuejing Liu,
  Jiawei Liu, Chenglong Liu, Yang Liu, Dayiheng Liu, Shixuan Liu, Dunjie Lu,
  Ruilin Luo, Chenxu Lv, Rui Men, Lingchen Meng, Xuancheng Ren, Xingzhang Ren,
  Sibo Song, Yuchong Sun, Jun Tang, Jianhong Tu, Jianqiang Wan, Peng Wang,
  Pengfei Wang, Qiuyue Wang, Yuxuan Wang, Tianbao Xie, Yiheng Xu, Haiyang Xu,
  Jin Xu, Zhibo Yang, Mingkun Yang, Jianxin Yang, An Yang, Bowen Yu, Fei Zhang,
  Hang Zhang, Xi Zhang, Bo Zheng, Humen Zhong, Jingren Zhou, Fan Zhou, Jing
  Zhou, Yuanzhi Zhu, and Ke Zhu.
\newblock Qwen3-vl technical report, 2025.

\bibitem[Baumli et~al.(2023)Baumli, Baveja, Behbahani, Chan, Comanici,
  Flennerhag, Gazeau, Holsheimer, Horgan, Laskin, et~al.]{baumli2023vision}
Kate Baumli, Satinder Baveja, Feryal Behbahani, Harris Chan, Gheorghe Comanici,
  Sebastian Flennerhag, Maxime Gazeau, Kristian Holsheimer, Dan Horgan, Michael
  Laskin, et~al.
\newblock Vision-language models as a source of rewards.
\newblock \emph{arXiv preprint arXiv:2312.09187}, 2023.

\bibitem[Black et~al.(2024)Black, Brown, Driess, Esmail, Equi, Finn, Fusai,
  Groom, Hausman, Ichter, et~al.]{black2024pi0visionlanguageactionflowmodel}
Kevin Black, Noah Brown, Danny Driess, Adnan Esmail, Michael Equi, Chelsea
  Finn, Niccolo Fusai, Lachy Groom, Karol Hausman, Brian Ichter, et~al.
\newblock $\pi_0$: A vision-language-action flow model for general robot
  control.
\newblock \emph{arXiv preprint arXiv:2410.24164}, 2024.

\bibitem[Chen et~al.(2021)Chen, Nair, and Finn]{chen2021learning}
Annie~S Chen, Suraj Nair, and Chelsea Finn.
\newblock Learning generalizable robotic reward functions from ``in-the-wild''
  human videos.
\newblock In \emph{Proceedings of Robotics: Science and Systems (RSS)}, 2021.

\bibitem[Chen et~al.(2025)Chen, Tian, Liu, Zhou, Li, and Zhao]{chen2025conrft}
Yuhui Chen, Shuai Tian, Shugao Liu, Yingting Zhou, Haoran Li, and Dongbin Zhao.
\newblock Conrft: A reinforced fine-tuning method for vla models via
  consistency policy.
\newblock In \emph{Proceedings of Robotics: Science and Systems, {RSS} 2025,
  Los Angeles, CA, USA, Jun 21-25, 2025}, 2025.

\bibitem[Chu et~al.(2025)Chu, Zhai, Yang, Tong, Xie, Schuurmans, Le, Levine,
  and Ma]{chu2025sftmemorizesrlgeneralizes}
Tianzhe Chu, Yuexiang Zhai, Jihan Yang, Shengbang Tong, Saining Xie, Dale
  Schuurmans, Quoc~V. Le, Sergey Levine, and Yi Ma.
\newblock Sft memorizes, rl generalizes: A comparative study of foundation
  model post-training, 2025.

\bibitem[Du et~al.(2023)Du, Konyushkova, Denil, Raju, Landon, Hill, de~Freitas,
  and Cabi]{du2023vision}
Yuqing Du, Ksenia Konyushkova, Misha Denil, Akhil Raju, Jessica Landon, Felix
  Hill, Nando de Freitas, and Serkan Cabi.
\newblock Vision-language models as success detectors.
\newblock \emph{arXiv preprint arXiv:2303.07280}, 2023.

\bibitem[Feng et~al.(2025)Feng, Zhang, Li, Fan, Chen, Jiang, Zheng, Sun, Zhang,
  Sun, Feng, Pei, Cai, and Yue]{feng2025onethinkerallinonereasoningmodel}
Kaituo Feng, Manyuan Zhang, Hongyu Li, Kaixuan Fan, Shuang Chen, Yilei Jiang,
  Dian Zheng, Peiwen Sun, Yiyuan Zhang, Haoze Sun, Yan Feng, Peng Pei, Xunliang
  Cai, and Xiangyu Yue.
\newblock Onethinker: All-in-one reasoning model for image and video, 2025.

\bibitem[Guo et~al.(2025{\natexlab{a}})Guo, Yang, Zhang, Song, Zhang, Xu, Zhu,
  Ma, Wang, Bi, et~al.]{guo2025deepseek}
Daya Guo, Dejian Yang, Haowei Zhang, Junxiao Song, Ruoyu Zhang, Runxin Xu,
  Qihao Zhu, Shirong Ma, Peiyi Wang, Xiao Bi, et~al.
\newblock Deepseek-r1: Incentivizing reasoning capability in llms via
  reinforcement learning.
\newblock \emph{arXiv preprint arXiv:2501.12948}, 2025{\natexlab{a}}.

\bibitem[Guo et~al.(2025{\natexlab{b}})Guo, Shi, Chen, and
  Finn]{guo2025ctrlworldcontrollablegenerativeworld}
Yanjiang Guo, Lucy~Xiaoyang Shi, Jianyu Chen, and Chelsea Finn.
\newblock Ctrl-world: A controllable generative world model for robot
  manipulation.
\newblock \emph{arXiv preprint arXiv:2510.10125}, 2025{\natexlab{b}}.

\bibitem[Jiang et~al.(2025{\natexlab{a}})Jiang, Chen, Huang, Chen, Zhou, Liao,
  He, Liu, Li, Yao, and
  Ren]{jiang2025enerverseacenvisioningembodiedenvironments}
Yuxin Jiang, Shengcong Chen, Siyuan Huang, Liliang Chen, Pengfei Zhou, Yue
  Liao, Xindong He, Chiming Liu, Hongsheng Li, Maoqing Yao, and Guanghui Ren.
\newblock Enerverse-ac: Envisioning embodied environments with action
  condition.
\newblock \emph{arXiv preprint arXiv:2505.09723}, 2025{\natexlab{a}}.

\bibitem[Jiang et~al.(2025{\natexlab{b}})Jiang, Liu, Qin, Tian, Zheng, Zhou,
  Yu, Li, and Zhao]{jiang2025world4rldiffusionworldmodels}
Zhennan Jiang, Kai Liu, Yuxin Qin, Shuai Tian, Yupeng Zheng, Mingcai Zhou, Chao
  Yu, Haoran Li, and Dongbin Zhao.
\newblock World4rl: Diffusion world models for policy refinement with
  reinforcement learning for robotic manipulation.
\newblock \emph{arXiv preprint arXiv:2509.19080}, 2025{\natexlab{b}}.

\bibitem[Jiang et~al.(2026)Jiang, Zhou, Jiang, Huang, Wei, Chen, Zhou, Guo,
  Lin, Zhang, Wang, Li, Zhao, and Yu]{jiang2026wovrworldmodelsreliable}
Zhennan Jiang, Shangqing Zhou, Yutong Jiang, Zefang Huang, Mingjie Wei, Yuhui
  Chen, Tianxing Zhou, Zhen Guo, Hao Lin, Quanlu Zhang, Yu Wang, Haoran Li,
  Dongbin Zhao, and Chao Yu.
\newblock Wovr: World models as reliable simulators for post-training vla
  policies with rl, 2026.

\bibitem[Kim et~al.(2025)Kim, Finn, and Liang]{kim2025fine}
Moo~Jin Kim, Chelsea Finn, and Percy Liang.
\newblock Fine-tuning vision-language-action models: Optimizing speed and
  success.
\newblock \emph{arXiv preprint arXiv:2502.19645}, 2025.

\bibitem[Lee et~al.(2026)Lee, Wagenmaker, Pertsch, Liang, Levine, and
  Finn]{lee2026roborewardgeneralpurposevisionlanguagereward}
Tony Lee, Andrew Wagenmaker, Karl Pertsch, Percy Liang, Sergey Levine, and
  Chelsea Finn.
\newblock Roboreward: General-purpose vision-language reward models for
  robotics, 2026.

\bibitem[Li et~al.(2025{\natexlab{a}})Li, Chen, Cui, Liu, Liu, Zhou, Zhang, and
  Zhao]{li2025surveyvisionlanguageactionmodelsembodied}
Haoran Li, Yuhui Chen, Wenbo Cui, Weiheng Liu, Kai Liu, Mingcai Zhou, Zhengtao
  Zhang, and Dongbin Zhao.
\newblock Survey of vision-language-action models for embodied manipulation.
\newblock \emph{arXiv preprint arXiv:2508.15201}, 2025{\natexlab{a}}.

\bibitem[Li et~al.(2025{\natexlab{b}})Li, Ding, Suo, Wang, Ge, Zang, Yu, Sun,
  Zhang, Wang, and Su]{li2025vlarftvisionlanguageactionreinforcementfinetuning}
Hengtao Li, Pengxiang Ding, Runze Suo, Yihao Wang, Zirui Ge, Dongyuan Zang,
  Kexian Yu, Mingyang Sun, Hongyin Zhang, Donglin Wang, and Weihua Su.
\newblock Vla-rft: Vision-language-action reinforcement fine-tuning with
  verified rewards in world simulators.
\newblock \emph{arXiv preprint arXiv:2510.00406}, 2025{\natexlab{b}}.

\bibitem[Li et~al.(2025{\natexlab{c}})Li, Zhu, Wen, Shen, and
  Xu]{li2025worldevalworldmodelrealworld}
Yaxuan Li, Yichen Zhu, Junjie Wen, Chaomin Shen, and Yi Xu.
\newblock Worldeval: World model as real-world robot policies evaluator.
\newblock \emph{arXiv preprint arXiv:2505.19017}, 2025{\natexlab{c}}.

\bibitem[Liao et~al.(2025)Liao, Zhou, Huang, Yang, Chen, Jiang, Hu, Cai, Liu,
  Luo, Chen, Yan, Yao, and Ren]{liao2025genieenvisionerunifiedworld}
Yue Liao, Pengfei Zhou, Siyuan Huang, Donglin Yang, Shengcong Chen, Yuxin
  Jiang, Yue Hu, Jingbin Cai, Si Liu, Jianlan Luo, Liliang Chen, Shuicheng Yan,
  Maoqing Yao, and Guanghui Ren.
\newblock Genie envisioner: A unified world foundation platform for robotic
  manipulation.
\newblock \emph{arXiv preprint arXiv:2508.05635}, 2025.

\bibitem[Liu et~al.(2023)Liu, Zhu, Gao, Feng, Liu, Zhu, and
  Stone]{liu2023liberobenchmarkingknowledgetransfer}
Bo Liu, Yifeng Zhu, Chongkai Gao, Yihao Feng, Qiang Liu, Yuke Zhu, and Peter
  Stone.
\newblock Libero: Benchmarking knowledge transfer for lifelong robot learning.
\newblock \emph{arXiv preprint arXiv:2306.03310}, 2023.

\bibitem[Liu et~al.(2026)Liu, Gao, Wei, Chen, Liao, Wu, Yu, and
  Wang]{liu2026rlbringvlageneralization}
Jijia Liu, Feng Gao, Bingwen Wei, Xinlei Chen, Qingmin Liao, Yi Wu, Chao Yu,
  and Yu Wang.
\newblock What can rl bring to vla generalization? an empirical study.
\newblock \emph{arXiv preprint arXiv:2505.19789}, 2026.

\bibitem[Lu et~al.(2025)Lu, Guo, Zhang, Zhou, Jiang, Gao, Tang, and
  Wang]{lu2025vlarlmasterfulgeneralrobotic}
Guanxing Lu, Wenkai Guo, Chubin Zhang, Yuheng Zhou, Haonan Jiang, Zifeng Gao,
  Yansong Tang, and Ziwei Wang.
\newblock Vla-rl: Towards masterful and general robotic manipulation with
  scalable reinforcement learning.
\newblock \emph{arXiv preprint arXiv:2505.18719}, 2025.

\bibitem[Luo et~al.(2025)Luo, Xu, Wu, and Levine]{luo2025precise}
Jianlan Luo, Charles Xu, Jeffrey Wu, and Sergey Levine.
\newblock Precise and dexterous robotic manipulation via human-in-the-loop
  reinforcement learning.
\newblock \emph{Science Robotics}, 10\penalty0 (105):\penalty0 eads5033, 2025.

\bibitem[Luu et~al.(2025)Luu, Lee, Lee, Kim, Kim, and Yoo]{luu2025erlvlm}
Tung~M. Luu, Younghwan Lee, Donghoon Lee, Sunho Kim, Min~Jun Kim, and Chang~D.
  Yoo.
\newblock Erl-vlm: Enhancing rating-based reinforcement learning to effectively
  leverage feedback from large vision-language models.
\newblock \emph{arXiv preprint arXiv:2506.12822}, 2025.

\bibitem[Ma et~al.(2023{\natexlab{a}})Ma, Liang, Som, Kumar, Zhang, Bastani,
  and Jayaraman]{ma2023liv}
Yecheng~Jason Ma, William Liang, Vaidehi Som, Vikash Kumar, Amy Zhang, Osbert
  Bastani, and Dinesh Jayaraman.
\newblock {LIV}: Language-image representations and rewards for robotic
  control.
\newblock In \emph{International Conference on Machine Learning}, pages
  23301--23320. PMLR, 2023{\natexlab{a}}.

\bibitem[Ma et~al.(2023{\natexlab{b}})Ma, Sodhani, Jayaraman, Bastani, Kumar,
  and Zhang]{ma2022vip}
Yecheng~Jason Ma, Shagun Sodhani, Dinesh Jayaraman, Osbert Bastani, Vikash
  Kumar, and Amy Zhang.
\newblock Vip: Towards universal visual reward and representation via
  value-implicit pre-training.
\newblock In \emph{The Eleventh International Conference on Learning
  Representations}, 2023{\natexlab{b}}.

\bibitem[Ma et~al.(2024)Ma, Hejna, Wahid, Fu, Shah, Liang, Xu, Kirmani, Xu,
  Driess, Xiao, Tompson, Bastani, Jayaraman, Yu, Zhang, Sadigh, and
  Xia]{ma2024gvl}
Yecheng~Jason Ma, Joey Hejna, Ayzaan Wahid, Chuyuan Fu, Dhruv Shah, Jacky
  Liang, Zhuo Xu, Sean Kirmani, Peng Xu, Danny Driess, Ted Xiao, Jonathan
  Tompson, Osbert Bastani, Dinesh Jayaraman, Wenhao Yu, Tingnan Zhang, Dorsa
  Sadigh, and Fei Xia.
\newblock Vision language models are in-context value learners.
\newblock \emph{arXiv preprint arXiv:2411.04549}, 2024.

\bibitem[Pan et~al.(2026)Pan, Feng, Zhang, Li, Song, Qu, Wang, Li, Xiong, Chen,
  Liu, and Luo]{pan2026sopscalableonlineposttraining}
Mingjie Pan, Siyuan Feng, Qinglin Zhang, Xinchen Li, Jianheng Song, Chendi Qu,
  Yi Wang, Chuankang Li, Ziyu Xiong, Zhi Chen, Yi Liu, and Jianlan Luo.
\newblock Sop: A scalable online post-training system for
  vision-language-action models.
\newblock \emph{arXiv preprint arXiv:2601.03044}, 2026.

\bibitem[Quevedo et~al.(2025)Quevedo, Sharma, Sun, Suryavanshi, Liang, and
  Yang]{quevedo2025worldgymworldmodelenvironment}
Julian Quevedo, Ansh~Kumar Sharma, Yixiang Sun, Varad Suryavanshi, Percy Liang,
  and Sherry Yang.
\newblock Worldgym: World model as an environment for policy evaluation.
\newblock \emph{arXiv preprint arXiv:2506.00613}, 2025.

\bibitem[Rocamonde et~al.(2023)Rocamonde, Montesinos, Nava, Perez, and
  Lindner]{rocamonde2023vision}
Juan Rocamonde, Victoriano Montesinos, Elvis Nava, Ethan Perez, and David
  Lindner.
\newblock Vision-language models are zero-shot reward models for reinforcement
  learning.
\newblock \emph{arXiv preprint arXiv:2310.12921}, 2023.

\bibitem[Schulman et~al.(2017)Schulman, Wolski, Dhariwal, Radford, and
  Klimov]{schulman2017proximal}
John Schulman, Filip Wolski, Prafulla Dhariwal, Alec Radford, and Oleg Klimov.
\newblock Proximal policy optimization algorithms.
\newblock \emph{arXiv preprint arXiv:1707.06347}, 2017.

\bibitem[Sermanet et~al.(2016)Sermanet, Xu, and
  Levine]{sermanet2016unsupervised}
Pierre Sermanet, Kelvin Xu, and Sergey Levine.
\newblock Unsupervised perceptual rewards for imitation learning.
\newblock \emph{arXiv preprint arXiv:1612.06699}, 2016.

\bibitem[Shao et~al.(2020)Shao, Migimatsu, Zhang, Yang, and
  Bohg]{shao2020concept}
Lin Shao, Toki Migimatsu, Qiang Zhang, Karen Yang, and Jeannette Bohg.
\newblock Concept2robot: Learning manipulation concepts from instructions and
  human demonstrations.
\newblock In \emph{Proceedings of Robotics: Science and Systems (RSS)}, 2020.

\bibitem[Shao et~al.(2024)Shao, Wang, Zhu, Xu, Song, Bi, Zhang, Zhang, Li, Wu,
  and Guo]{shao2024deepseekmathpushinglimitsmathematical}
Zhihong Shao, Peiyi Wang, Qihao Zhu, Runxin Xu, Junxiao Song, Xiao Bi, Haowei
  Zhang, Mingchuan Zhang, Y.~K. Li, Y. Wu, and Daya Guo.
\newblock Deepseekmath: Pushing the limits of mathematical reasoning in open
  language models.
\newblock \emph{arXiv preprint arXiv:2402.03300}, 2024.

\bibitem[Singh et~al.(2025)Singh, Bhaskar, Yu, Chakraborty, Dasyam, Bedi, and
  Tokekar]{singh2025varp}
Anukriti Singh, Amisha Bhaskar, Peihong Yu, Souradip Chakraborty, Ruthwik
  Dasyam, Amrit Bedi, and Pratap Tokekar.
\newblock Varp: Reinforcement learning from vision-language model feedback with
  agent-regularized preferences.
\newblock \emph{arXiv preprint arXiv:2503.13817}, 2025.

\bibitem[Sontakke et~al.(2024)Sontakke, Zhang, Arnold, Pertsch, B{\i}y{\i}k,
  Sadigh, Finn, and Itti]{sontakke2024roboclip}
Sumedh Sontakke, Jesse Zhang, S{\'e}b Arnold, Karl Pertsch, Erdem B{\i}y{\i}k,
  Dorsa Sadigh, Chelsea Finn, and Laurent Itti.
\newblock Roboclip: One demonstration is enough to learn robot policies.
\newblock \emph{Advances in Neural Information Processing Systems}, 36, 2024.

\bibitem[Venkataraman et~al.(2024)Venkataraman, Wang, Wang, Erickson, and
  Held]{venkataraman2024offlinevlm}
Sreyas Venkataraman, Yufei Wang, Ziyu Wang, Zackory Erickson, and David Held.
\newblock Real-world offline reinforcement learning from vision language model
  feedback.
\newblock \emph{arXiv preprint arXiv:2411.05273}, 2024.

\bibitem[Venuto et~al.(2024)Venuto, Islam, Klissarov, Precup, Yang, and
  Anand]{venuto2024code}
David Venuto, Sami~Nur Islam, Martin Klissarov, Doina Precup, Sherry Yang, and
  Ankit Anand.
\newblock Code as reward: Empowering reinforcement learning with vlms.
\newblock \emph{arXiv preprint arXiv:2402.04764}, 2024.

\bibitem[Wan et~al.(2025)Wan, Wang, Ai, Wen, Mao, Xie, Chen, Yu, Zhao, Yang,
  et~al.]{wan2025wanopenadvancedlargescale}
Team Wan, Ang Wang, Baole Ai, Bin Wen, Chaojie Mao, Chen-Wei Xie, Di Chen,
  Feiwu Yu, Haiming Zhao, Jianxiao Yang, et~al.
\newblock Wan: Open and advanced large-scale video generative models.
\newblock \emph{arXiv preprint arXiv:2503.20314}, 2025.

\bibitem[Wang et~al.(2024)Wang, Sun, Zhang, Xian, Biyik, Held, and
  Erickson]{wang2024rlvlmf}
Yufei Wang, Zhanyi Sun, Jesse Zhang, Zhou Xian, Erdem Biyik, David Held, and
  Zackory Erickson.
\newblock Rl-vlm-f: Reinforcement learning from vision-language foundation
  model feedback.
\newblock \emph{arXiv preprint arXiv:2402.03681}, 2024.

\bibitem[Xiao et~al.(2025)Xiao, Yang, Chang, Chen, Xiong, Xu, Zheng, and
  Zhang]{xiao2025worldenvleveragingworldmodel}
Junjin Xiao, Yandan Yang, Xinyuan Chang, Ronghan Chen, Feng Xiong, Mu Xu,
  Wei-Shi Zheng, and Qing Zhang.
\newblock World-env: Leveraging world model as a virtual environment for vla
  post-training.
\newblock \emph{arXiv preprint arXiv:2509.24948}, 2025.

\bibitem[Yang et~al.(2024{\natexlab{a}})Yang, Tjia, Berg, Damen, Agrawal, and
  Gupta]{yang2024rank2reward}
Daniel Yang, Davin Tjia, Jacob Berg, Dima Damen, Pulkit Agrawal, and Abhishek
  Gupta.
\newblock Rank2reward: Learning shaped reward functions from passive video.
\newblock \emph{arXiv preprint arXiv:2404.14735}, 2024{\natexlab{a}}.

\bibitem[Yang et~al.(2023)Yang, Mark, Vu, Sharma, Bohg, and
  Finn]{yang2023robot}
Jingyun Yang, Max~Sobol Mark, Brandon Vu, Archit Sharma, Jeannette Bohg, and
  Chelsea Finn.
\newblock Robot fine-tuning made easy: Pre-training rewards and policies for
  autonomous real-world reinforcement learning, 2023.

\bibitem[Yang et~al.(2024{\natexlab{b}})Yang, Chen, Qiu, Wu, Wang, Lin, Guan,
  and He]{yang2024adapt2reward}
Yanting Yang, Minghao Chen, Qibo Qiu, Jiahao Wu, Wenxiao Wang, Binbin Lin, Ziyu
  Guan, and Xiaofei He.
\newblock Adapt2reward: Adapting video-language models to generalizable robotic
  rewards via failure prompts.
\newblock \emph{arXiv preprint arXiv:2407.14872}, 2024{\natexlab{b}}.

\bibitem[Yu et~al.(2025)Yu, Wang, Guo, Lin, Xu, Zang, Zhang, Wu, Zhu, Hu,
  et~al.]{yu2025rlinf}
Chao Yu, Yuanqing Wang, Zhen Guo, Hao Lin, Si Xu, Hongzhi Zang, Quanlu Zhang,
  Yongji Wu, Chunyang Zhu, Junhao Hu, et~al.
\newblock Rlinf: Flexible and efficient large-scale reinforcement learning via
  macro-to-micro flow transformation.
\newblock \emph{arXiv preprint arXiv:2509.15965}, 2025.

\bibitem[Yuan et~al.(2024)Yuan, Mu, Tao, Fang, Zhang, and
  Su]{yuan2024policydecoratormodelagnosticonline}
Xiu Yuan, Tongzhou Mu, Stone Tao, Yunhao Fang, Mengke Zhang, and Hao Su.
\newblock Policy decorator: Model-agnostic online refinement for large policy
  model, 2024.

\bibitem[Zang et~al.(2025)Zang, Wei, Xu, Wu, Guo, Wang, Lin, Wang, Shi, Xie,
  Xu, Liu, Chen, Tang, Zhang, Zhang, Yu, and
  Wang]{zang2025rlinfvlaunifiedefficientframework}
Hongzhi Zang, Mingjie Wei, Si Xu, Yongji Wu, Zhen Guo, Yuanqing Wang, Hao Lin,
  Peihong Wang, Liangzhi Shi, Yuqing Xie, Zhexuan Xu, Zhihao Liu, Kang Chen,
  Wenhao Tang, Quanlu Zhang, Weinan Zhang, Chao Yu, and Yu Wang.
\newblock Rlinf-vla: A unified and efficient framework for reinforcement
  learning of vision-language-action models, 2025.

\bibitem[Zang et~al.(2026)Zang, Yu, Lin, Zhou, Huang, Guo, Xu, Sheng, Zhou,
  Zhang, Gao, Tang, Yue, Zhang, Chen, Yu, and
  Wang]{zang2026rlinfuserunifiedextensiblerealworld}
Hongzhi Zang, Shu'ang Yu, Hao Lin, Tianxing Zhou, Zefang Huang, Zhen Guo, Xin
  Xu, Yuze Sheng, Jiakai Zhou, Shizhe Zhang, Feng Gao, Wenhao Tang, Yufeng Yue,
  Quanlu Zhang, Xinlei Chen, Chao Yu, and Yu Wang.
\newblock User: A unified and extensible system for online real-world policy
  learning in embodied ai, 2026.

\bibitem[Zhang et~al.(2025)Zhang, Luo, Anwar, Sontakke, Lim, Thomason,
  B{\i}y{\i}k, and Zhang]{zhang2025rewind}
Jiahui Zhang, Yusen Luo, Abrar Anwar, Sumedh~A. Sontakke, Joseph~J. Lim, Jesse
  Thomason, Erdem B{\i}y{\i}k, and Jesse Zhang.
\newblock Rewind: Language-guided rewards teach robot policies without new
  demonstrations.
\newblock \emph{arXiv preprint arXiv:2505.10911}, 2025.

\bibitem[Zhu et~al.(2025{\natexlab{a}})Zhu, Wu, Guo, Liu, Cheang, and
  Kong]{zhu2025irasimfinegrainedworldmodel}
Fangqi Zhu, Hongtao Wu, Song Guo, Yuxiao Liu, Chilam Cheang, and Tao Kong.
\newblock Irasim: A fine-grained world model for robot manipulation.
\newblock \emph{arXiv preprint arXiv:2406.14540}, 2025{\natexlab{a}}.

\bibitem[Zhu et~al.(2025{\natexlab{b}})Zhu, Yan, Hong, Shou, Ma, and
  Guo]{zhu2025wmpoworldmodelbasedpolicy}
Fangqi Zhu, Zhengyang Yan, Zicong Hong, Quanxin Shou, Xiao Ma, and Song Guo.
\newblock Wmpo: World model-based policy optimization for
  vision-language-action models.
\newblock \emph{arXiv preprint arXiv:2511.09515}, 2025{\natexlab{b}}.

\end{thebibliography}
}


\end{document}